\documentclass[conference]{IEEEtran}
\IEEEoverridecommandlockouts

\usepackage{cite}
\usepackage{amsmath,amssymb,amsfonts}
\usepackage{algorithmic}
\usepackage{graphicx}
\usepackage{textcomp}
\usepackage{xcolor}
\usepackage{multirow}

\usepackage{comment}
\usepackage{tabularx}
\usepackage{makecell}
\usepackage[table]{xcolor}
\usepackage{multirow}
\usepackage{array}
\usepackage{hyperref}
\hypersetup{hidelinks} 
\usepackage{booktabs}
\usepackage{amsmath}
\usepackage{amssymb}
\usepackage{caption}
\usepackage{bm}
\IfFileExists{jabbrv.sty}{\usepackage{jabbrv}}{}
\usepackage{balance}
\usepackage{etoolbox}
\providecommand{\savepointas}[4]{}
\providecommand{\savepicturepage}[2]{}
\providecommand{\pgfsyspdfmark}[3]{}

\def\BibTeX{{\rm B\kern-.05em{\sc i\kern-.025em b}\kern-.08em
    T\kern-.1667em\lower.7ex\hbox{E}\kern-.125emX}}
\begin{document}

\title{Enhancing Zero-Shot Intention Decoding \\by Focusing on the Speech Planning Phase
\thanks{This work was partly supported by the Institute of Information \& Communications Technology Planning \& Evaluation (IITP) grant funded by the Korea government (MSIT) (No. RS-2019-II190079, Artificial Intelligence Graduate School Program (Korea University)) and the National Research Foundation of Korea (NRF) grant funded by the Korea government (MSIT) (No. RS-2026-25608054, Development of Agentic Brain-To-Speech Technology Based on a Neural Foundation Model).}
}

\author{

\IEEEauthorblockN{Ha-Na Jo}
\IEEEauthorblockA{\textit{Dept. of Artificial Intelligence} \\
\textit{Korea University} \\
Seoul, Republic of Korea \\ 
hn\_jo@korea.ac.kr}

\and

\IEEEauthorblockN{Eunyeong Ko}
\IEEEauthorblockA{\textit{Dept. of Artificial Intelligence} \\
\textit{Korea University} \\
Seoul, Republic of Korea \\
eunyeong\_ko@korea.ac.kr} \\

\and

\IEEEauthorblockN{Jung-Sun Lee}
\IEEEauthorblockA{\textit{Dept. of Artificial Intelligence} \\
\textit{Korea University}\\
Seoul, Republic of Korea \\
jungsun\_lee@korea.ac.kr}

}

\maketitle


\begin{abstract} 
Zero-shot intention decoding is important for speech brain--computer interfaces (BCIs), where neural activity at inference may differ from controlled conditions used for model training. This challenge becomes pronounced in noisy speech, where target-related planning activity coexists with concurrent articulation and other interfering processes. We investigate whether focusing on speech-planning-related activity provides a more transferable representation for zero-shot decoding. We jointly train electroencephalogram (EEG) decoders using overt and imagined speech to emphasize shared planning-related activity, then restrict training and inference to an early post-cue interval of 0.1--0.5 s. Experiments with five EEG decoding architectures show that joint imagined--overt training consistently improves zero-shot decoding over imagined-only training, while planning-phase-focused learning achieves further gains across all models. Temporal ablation shows that performance peaks in the early planning window and decreases in later windows. These results suggest that focusing on the speech planning phase supports robust zero-shot intention decoding under noisy speech conditions.
\end{abstract}


\section{INTRODUCTION}

Brain--computer interfaces (BCIs) aim to decode users' internal states or intentions directly from neural activity, providing an alternative communication pathway independent of conventional motor output, unlike approaches that recognize externally observable movements, such as gestures \cite{lee2006gesture,jeong2022competition}. Among non-invasive approaches, electroencephalogram (EEG)-based speech decoding has received increasing attention because imagined speech offers an intuitive means of expressing linguistic intention without overt articulation \cite{lopez2022state,lee2021decoding,lee2023voicereconstruction}. Recent studies have explored increasingly advanced decoding models for speech imagery; however, reliable EEG-based intention decoding remains challenging because speech-related neural signals are weak and highly variable.

For practical BCI applications, a decoder should ideally recognize a user's intention without requiring labeled data from every target condition. Such zero-shot decoding is particularly important when the neural distribution at inference differs from the controlled condition used for model training. EEG decoding is known to be sensitive to distribution shifts across subjects, sessions, and recording conditions, which can substantially degrade generalization \cite{saha2020variability,li2026crosssubject}. However, prior studies of brain-signal analysis have often been conducted under controlled experimental conditions \cite{ahn2023multiscale,yu2019weighted,jin2025systematic}.

This limitation is particularly relevant to speech BCI, where speech-related intention often coexists with other ongoing processes in realistic scenarios. Concurrent cognitive demands can alter neural representations and reduce EEG decoding performance, suggesting that information learned under clean conditions may not transfer directly to noisier inference environments \cite{liu2026cognitive}. When analyzing complex signals, researchers often distinguish task-relevant information from irrelevant variability \cite{zhao2020diagnosis,lee2022hierspeech}. We apply this principle to speech production timing to identify planning-related neural activity rather than modeling external acoustic signals \cite{planning1,kim2021fregan,choi2023diffhiervc}. Speech generation involves a planning stage preceding articulation, and electrophysiological studies have shown that speech preparation and planning-related activity emerge within the early period before overt motor execution becomes dominant \cite{planning2}. Importantly, this planning-related component is present in both overt and imagined speech, whereas overt speech additionally includes articulation-related processes. This shared activity may support EEG-based intention decoding without audible speech, unlike acoustic modeling approaches \cite{choi2024dddmvc,lee2025hierspeechpp}.

\begin{figure*}[t]
    \centering
    \includegraphics[width=\linewidth]{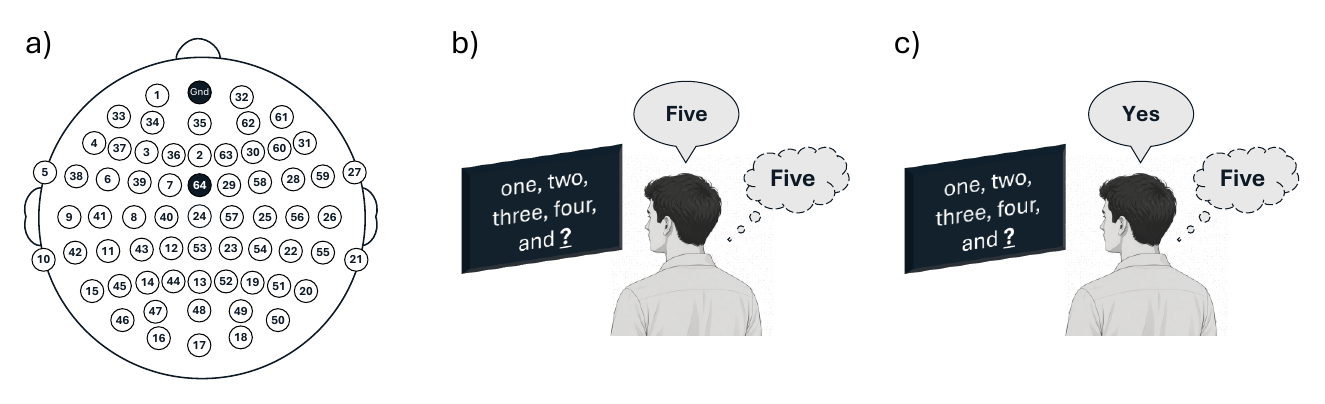}
    \caption{Zero-shot intention decoding setup: (a) EEG electrodes; (b) clean overt or imagined speech for training; (c) noisy inference with an internal target and concurrent fixed overt response.}
    \label{fig:setup}
\end{figure*}

Motivated by these observations, we investigate whether focusing on speech planning (SP) improves zero-shot intention decoding under noisy speech conditions. We jointly train EEG decoders on overt and imagined speech to emphasize their shared planning-related representations. We then restrict learning to an early planning-phase window to reduce articulation-specific activity while preserving intention-related information. Finally, we evaluate clean-to-noisy zero-shot transfer across EEG models and post-cue windows without target-condition training or adaptation \cite{rel-deepconvnet,rel-eegnet,rel-eegconformer,rel-ctnet}. 

\section{METHODS}

\subsection{Participants}
Twenty healthy participants (12 males and 8 females; age: 26.70 $\pm$ 2.36 years, range: 24--31 years) participated in the study. All participants were native Korean speakers and had normal or corrected-to-normal vision, no hearing difficulties, and no reported history of neurological or psychiatric disorders. The study was approved by the Korea University IRB (KUIRB-2025-0547-01), and all participants provided written informed consent before participation.

\subsection{Experimental Paradigm}
As shown in Fig.~\ref{fig:setup}, EEG was recorded under clean and noisy conditions with four target classes of well-learned verbal sequences. Clean sessions required overtly producing or imagining each target. In noisy sessions, participants internally maintained the target while repeatedly producing a fixed Korean monosyllable; the class label corresponded to the internal target, not the overt utterance.

We adapted an automatic speech paradigm based on well-learned sequences that require relatively little cognitive effort, enabling concurrent speech \cite{hana-winter}. The fixed utterance was ``ne'' (``yes''), a simple, common response with minimal cognitive demand. We shortened the original 3 s cue and 2 s rest to 2 s and 1 s, respectively. Each participant completed 400 trials per session.

\subsection{EEG Acquisition and Preprocessing}
EEG signals were recorded using a BrainAmp amplifier (Brain Products, Germany) at a sampling rate of 500 Hz. Sixty-four Ag/AgCl electrodes were positioned according to the international 10--20 system, with FCz used as the reference and FPz as the ground electrode. Electrode impedance was maintained below 20 k$\Omega$.

EEG preprocessing was performed using MNE-Python \cite{mne}. Signals were band-pass filtered between 1 and 50 Hz. Bad channels were identified by channel-wise kurtosis, and those above a threshold of 3 were interpolated \cite{kurtosis}.

EEG signals were segmented into 2 s epochs aligned to cue onset, yielding $64 \times 1000$ samples per trial.

\subsection{Training Strategy}
We formulate the three speech conditions in terms of speech planning and articulation components:
\begin{align*}
\mathbf{x}_{\mathrm{imagined}} &= \mathbf{p}, \\
\mathbf{x}_{\mathrm{overt}} &= \mathbf{p} + \mathbf{a}_{\mathrm{target}}, \\
\mathbf{x}_{\mathrm{noisy}} &= \mathbf{p} + \mathbf{a}_{\mathrm{concurrent}},
\end{align*}
where $\mathbf{p}$ denotes target-related speech planning activity, $\mathbf{a}_{\mathrm{target}}$ target-related articulation, and $\mathbf{a}_{\mathrm{concurrent}}$ concurrent articulation unrelated to the target intention.

\begin{table*}[t]
\centering
\small
\setlength{\tabcolsep}{6pt}
\renewcommand{\arraystretch}{1.08}
\caption{Four-class accuracy (mean $\pm$ SD; $n=20$) for three training strategies. Bold: best per model; asterisks: improvement over full-window joint training (Holm-adjusted $p<0.05$).}
\label{tab:main_results}
\resizebox{\textwidth}{!}{%
\begin{tabular}{lcccccccc}
\toprule
\textbf{Model} & \textbf{Imagined} & \textbf{Overt} & \textbf{SP phase} & \textbf{All} & \textbf{Class 1} & \textbf{Class 2} & \textbf{Class 3} & \textbf{Class 4} \\
\midrule
ShallowConvNet \cite{rel-deepconvnet} & \checkmark &  &  & $26.69 \pm 2.31$ & $28.33 \pm 17.49$ & $26.60 \pm 13.36$ & $26.57 \pm 10.21$ & $25.27 \pm 12.81$ \\
 & \checkmark & \checkmark &  & $26.97 \pm 2.34$ & $25.50 \pm 11.60$ & $26.33 \pm 11.13$ & $25.03 \pm 12.31$ & $31.03 \pm 18.63$ \\
 & \checkmark & \checkmark & \checkmark & \cellcolor{gray!15}$\bm{29.12 \pm 3.46}$* & \cellcolor{gray!15}$34.60 \pm 14.75$ & \cellcolor{gray!15}$23.97 \pm 13.04$ & \cellcolor{gray!15}$30.27 \pm 14.60$ & \cellcolor{gray!15}$27.67 \pm 13.62$ \\
\midrule
DeepConvNet \cite{rel-deepconvnet} & \checkmark &  &  & $27.05 \pm 2.22$ & $25.33 \pm 10.54$ & $27.77 \pm 12.99$ & $26.63 \pm 13.53$ & $28.47 \pm 15.88$ \\
 & \checkmark & \checkmark &  & $27.35 \pm 2.50$ & $25.17 \pm 14.27$ & $28.93 \pm 16.38$ & $25.50 \pm 14.80$ & $29.80 \pm 19.51$ \\
 & \checkmark & \checkmark & \checkmark & \cellcolor{gray!15}$\bm{31.42 \pm 4.17}$* & \cellcolor{gray!15}$35.83 \pm 14.14$ & \cellcolor{gray!15}$28.80 \pm 8.05$ & \cellcolor{gray!15}$29.10 \pm 8.85$ & \cellcolor{gray!15}$31.93 \pm 9.59$ \\
\midrule
EEGNet \cite{rel-eegnet} & \checkmark &  &  & $28.38 \pm 3.20$ & $31.37 \pm 10.57$ & $28.43 \pm 10.27$ & $29.20 \pm 10.72$ & $24.50 \pm 10.59$ \\
 & \checkmark & \checkmark &  & $30.66 \pm 3.60$ & $30.47 \pm 15.87$ & $29.27 \pm 13.55$ & $31.30 \pm 14.39$ & $31.60 \pm 17.52$ \\
 & \checkmark & \checkmark & \checkmark & \cellcolor{gray!15}$\bm{33.77 \pm 5.97}$* & \cellcolor{gray!15}$37.13 \pm 16.16$ & \cellcolor{gray!15}$29.07 \pm 10.91$ & \cellcolor{gray!15}$31.23 \pm 13.21$ & \cellcolor{gray!15}$37.63 \pm 14.62$ \\
\midrule
EEGConformer \cite{rel-eegconformer} & \checkmark &  &  & $25.97 \pm 2.89$ & $25.07 \pm 7.88$ & $27.40 \pm 11.54$ & $26.23 \pm 12.86$ & $25.17 \pm 11.96$ \\
 & \checkmark & \checkmark &  & $27.20 \pm 2.17$ & $27.63 \pm 12.42$ & $28.77 \pm 12.42$ & $26.27 \pm 9.74$ & $26.13 \pm 12.66$ \\
 & \checkmark & \checkmark & \checkmark & \cellcolor{gray!15}$\bm{28.41 \pm 2.75}$ & \cellcolor{gray!15}$32.10 \pm 13.56$ & \cellcolor{gray!15}$24.87 \pm 11.40$ & \cellcolor{gray!15}$27.93 \pm 14.39$ & \cellcolor{gray!15}$28.73 \pm 16.18$ \\
\midrule
CTNet \cite{rel-ctnet} & \checkmark &  &  & $28.52 \pm 2.55$ & $29.30 \pm 14.51$ & $28.40 \pm 7.69$ & $30.57 \pm 10.49$ & $25.83 \pm 9.84$ \\
 & \checkmark & \checkmark &  & $30.74 \pm 3.33$ & $28.20 \pm 13.61$ & $29.67 \pm 13.55$ & $32.03 \pm 14.78$ & $33.07 \pm 20.27$ \\
 & \checkmark & \checkmark & \checkmark & \cellcolor{gray!15}$\bm{34.67 \pm 6.10}$* & \cellcolor{gray!15}$38.87 \pm 15.21$ & \cellcolor{gray!15}$31.87 \pm 8.10$ & \cellcolor{gray!15}$33.53 \pm 14.17$ & \cellcolor{gray!15}$34.43 \pm 12.17$ \\
\bottomrule
\end{tabular}}
\end{table*}

Because imagined and noisy speech share the planning-related component,
\[
\mathrm{Shared}
\left(
\mathbf{x}_{\mathrm{imagined}},
\mathbf{x}_{\mathrm{noisy}}
\right)
\approx
\mathbf{p},
\]
we first use imagined speech alone as the training source for zero-shot inference on the noisy condition. However, the noisy condition additionally contains concurrent articulation, introducing a larger distribution shift from imagined speech.

\begin{figure}[t]
    \centering
    \includegraphics[width=0.46\textwidth]{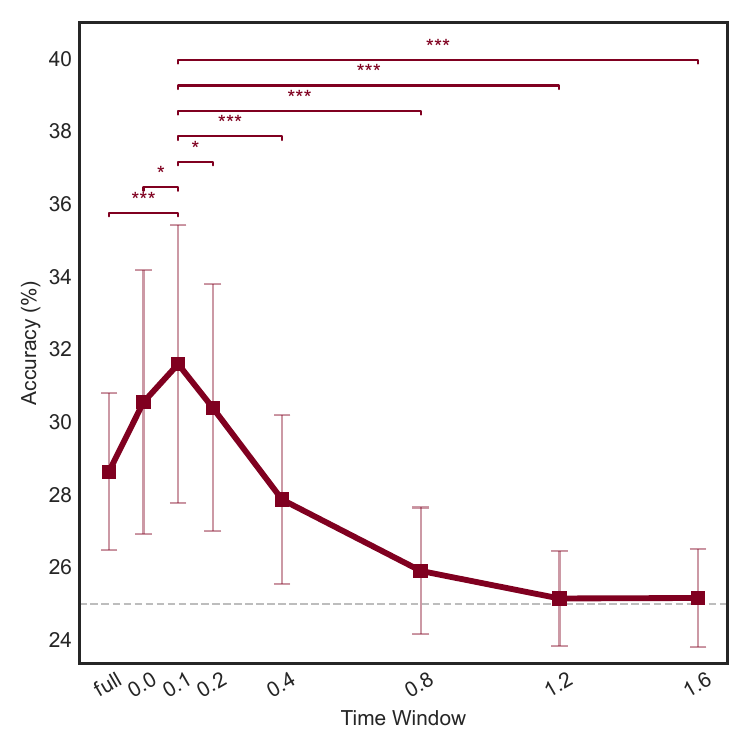}
    \caption{Time-window decoding (mean $\pm$ SD, $n=20$, five-model averages); Holm-adjusted $p$ vs. 0.1--0.5 s ($^{*}p<0.05$, $^{***}p<0.001$). Dashed: 25 \% chance.}
    \label{fig:temporal_ablation}

\end{figure}

To improve robustness to such articulation-related variability, we then jointly train the model using imagined and overt speech:
\[
\mathcal{D}_{\mathrm{joint}}
=
\mathcal{D}_{\mathrm{imagined}}
\cup
\mathcal{D}_{\mathrm{overt}}.
\]
Overt and imagined speech share the planning-related component,
\[
\mathrm{Shared}
\left(
\mathbf{x}_{\mathrm{overt}},
\mathbf{x}_{\mathrm{imagined}}
\right)
\approx
\mathbf{p},
\]
while overt speech additionally exposes the model to articulation-related activity. Joint training is therefore expected to retain the shared planning representation while improving robustness to speech-related variability. Nevertheless, residual articulation-related information may remain:
\[
\mathbf{z}_{\mathrm{joint}}
\approx
\mathbf{p}
+
\lambda \mathbf{a}_{\mathrm{target}},
\qquad
0 < \lambda < 1.
\]

To explicitly focus learning on speech planning, we further restrict the input to the early planning phase. Let $\mathcal{C}_{\tau}(\mathbf{x})$ denote temporal cropping over interval $\tau$. The interval $\tau=[0.1,\,0.5]$ s was selected based on prior neurophysiological findings associating early post-cue activity with speech planning prior to overt articulation \cite{planning1,planning2}. We define
\[
\mathbf{z}_{\mathrm{PF}}
=
f\!\left(
\mathcal{C}_{\tau}
\left(
\mathcal{D}_{\mathrm{joint}}
\right)
\right)
\approx
\mathbf{p},
\qquad
\tau=[0.1,\,0.5]~\mathrm{s},
\]
where $f(\cdot)$ denotes the decoding model. The same temporal crop is applied to the noisy condition during zero-shot inference, further suppressing articulation-related information and prioritizing the target-related planning component.

\subsection{Implementation Details}
We trained ShallowConvNet, DeepConvNet, EEGNet, EEGConformer, and CTNet for up to 500 epochs using cross-entropy, Adam, batch size 32, and learning rate $5 \times 10^{-4}$ \cite{rel-deepconvnet,rel-eegnet,rel-eegconformer,rel-ctnet}. Early stopping followed 50 epochs without training-accuracy improvement. Seeds were 92, 5, and 6; GPU: NVIDIA RTX 3090 Ti.

\begin{table}[t]
\centering
\small
\setlength{\tabcolsep}{4pt}
\renewcommand{\arraystretch}{1.05}
\caption{Permutation tests vs. chance (20 participants; 100 runs each).}
\label{tab:chance_perm}
\begin{tabular}{lcccc}
\toprule
\textbf{Model} & \textbf{Actual (\%)} & \textbf{Null Mean (\%)} & \textbf{Null Std (\%)} & \textbf{$p$} \\
\midrule
EEGNet & 33.77 & 24.96 & 0.68 & 0.0099 \\
CTNet  & 34.67 & 24.88 & 0.75 & 0.0099 \\
\bottomrule
\end{tabular}
\end{table}

\subsection{Evaluation Protocol}
Per participant, training used all 400 trials per clean condition (800 joint), with noisy testing without adaptation. Accuracy (25 \% chance) was averaged across 20 participants.

\subsection{Statistical Analysis}
Paired sign-flip tests compared full-window and SP joint training (Holm across five models) \cite{nichols2002nonparametric,holm1979simple}. Paired window tests used five-model averages per participant (Holm across seven comparisons); permutation tests assessed the two best models against chance \cite{ojala2010permutation}.

\section{RESULTS AND DISCUSSION}

\subsection{Effect of Joint Overt--Imagined Training}

Table~\ref{tab:main_results} summarizes zero-shot 4-class intention decoding performance under the three training settings. Imagined-only training serves as the baseline because imagined and noisy speech share target-related planning activity. However, noisy speech also includes concurrent articulation, creating a distribution shift.

Joint imagined--overt training improved accuracy over imagined-only training across all five models, indicating better transfer to noisy inference. These findings support the hypothesis that overt speech exposes the model to articulation-related variability while preserving planning-related activity shared with imagined speech. Joint training may therefore encourage representations centered on speech planning but more robust to the additional variability in noisy speech.

\subsection{Effect of Speech-Planning-Phase-Focused Learning}

SP-phase-focused joint training yielded the best accuracy across all five models (CTNet: 34.67 \%; EEGNet: 33.77 \%). Improvements over full-window joint training were statistically significant for four models after Holm correction ($p<0.05$), and permutation analysis confirmed above-chance performance for the two best models ($p=0.0099$; Table~\ref{tab:chance_perm}).

Figure~\ref{fig:temporal_ablation} shows performance peaking at 0.1--0.5 s and declining toward 25 \% chance in later windows. The early window outperformed all others (Holm-adjusted $p<0.05$), supporting the interpretation that planning-related activity may be less affected by subsequent articulation.


\section{CONCLUSION}

Joint imagined--overt training improved zero-shot intention decoding under noisy speech. Restricting learning to the 0.1--0.5 s speech-planning window further improved all five models, with performance declining in later windows. Focusing on this early phase improves transfer under concurrent articulation. Building on these findings, combining planning-focused EEG intention decoding with emotion-controllable speech synthesis could support more natural and expressive assistive communication \cite{cho2025emospherepp,cho2024emospheretts}.

\balance
\IfFileExists{jabbrv_IEEEtran.bst}{%
  \bibliographystyle{jabbrv_IEEEtran}%
}{%
  \bibliographystyle{IEEEtran}%
}
\bibliography{ref}

\end{document}